\documentclass[letterpaper]{article} 
\usepackage{aaai2027}  
\usepackage[hyphens]{url}  
\usepackage{graphicx} 
\usepackage{natbib}  
\usepackage{caption} 
\usepackage{algorithm}
\usepackage{algorithmic}
\usepackage{booktabs}
\usepackage{array}
\usepackage{colortbl}
\usepackage{placeins}
\usepackage{listings}
\usepackage{amsmath}
\usepackage{amssymb}
\lstdefinestyle{prompt}{
  basicstyle=\footnotesize\ttfamily,
  backgroundcolor=\color{gray!6},
  frame=single,
  framerule=0.35pt,
  rulecolor=\color{gray!45},
  framesep=4pt,
  framexleftmargin=4pt,
  framexrightmargin=4pt,
  framextopmargin=3pt,
  framexbottommargin=3pt,
  xleftmargin=0.25em,
  xrightmargin=0.25em,
  aboveskip=0.55\baselineskip,
  belowskip=0.9\baselineskip,
  captionpos=t,
  abovecaptionskip=0pt,
  belowcaptionskip=4pt,
  breaklines=true,
  breakatwhitespace=true,
  columns=fullflexible,
  keepspaces=true,
  showstringspaces=false,
  tabsize=2
}
\newcolumntype{L}[1]{>{\raggedright\arraybackslash}p{#1}}
\newcolumntype{C}[1]{>{\centering\arraybackslash}p{#1}}
\newcolumntype{G}[1]{>{\columncolor{gray!12}\centering\arraybackslash}p{#1}}

\title{COBIR: Adaptive Intervention-Mode Routing for Cost-Efficient Reasoning}
\author{
    Jinchang Zhang\textsuperscript{\rm 1,2}, Mingxuan Xia\textsuperscript{\rm 1,2},
    Ziyi Weng\textsuperscript{\rm 1}, Gongsheng Yuan\textsuperscript{\rm 1},\\
    Lei Feng\textsuperscript{\rm 1}, Zhen Zhu\textsuperscript{\rm 1},
    Peng Lu\textsuperscript{\rm 1}\corresponding, Haobo Wang\textsuperscript{\rm 1,2,3}
}
\affiliations{
    \textsuperscript{\rm 1}State Key Laboratory of Blockchain and Data Security, Zhejiang University\\
    \textsuperscript{\rm 2}Innovation and Management Center, School of Software Technology(Ningbo), Zhejiang University\\
    \textsuperscript{\rm 3}Hangzhou High-Tech Zone (Binjiang) Institute of Blockchain and Data Security\\
    \{zhangjinchang, xiamingxuan, peng.lu, wanghaobo\}@zju.edu.cn
}

\begin{document}

\maketitle

\begin{abstract}
Step-level collaborative reasoning aims to improve the accuracy--cost trade-off by allowing a weak model to generate most reasoning steps while selectively invoking a stronger model. Existing approaches primarily determine \emph{when} to invoke the strong model and typically rely on direct step regeneration, an intervention mode termed \textsc{Takeover}. While effective for severe reasoning failures, \textsc{Takeover} may discard useful partial reasoning and introduce context shifts when generation returns to the weak model. We therefore consider a complementary intervention mode, \textsc{Guidance}, in which the strong model evaluates an intercepted weak-model draft and provides targeted feedback for revision, enabling richer interaction in reasoning states that are locally correctable. Since neither intervention mode uniformly dominates across reasoning states, we propose \textbf{CO}unterfactual \textbf{B}ackward-recurrence \textbf{I}ntervention \textbf{R}outing (COBIR), which learns a lightweight hidden-state-based router to adaptively select between them. COBIR constructs paired counterfactual intervention trajectories to derive trajectory-level supervision, and trains the router with backward-recurrence targets that determine whether \textsc{Guidance} should be used immediately or reserved for a future route point under a limited \textsc{Guidance} budget. Across five mathematical reasoning benchmarks, COBIR with Qwen2.5-7B-Instruct outperforms the strongest baseline for each metric by \textbf{5.00}\,pp in average accuracy and \textbf{0.215} in average $\Delta$IBC. It also surpasses LLM-only inference by \textbf{6.94}\,pp in accuracy at lower strong-model cost. With Qwen3-4B-Instruct, COBIR achieves the lowest mean end-to-end latency (\textbf{10.10}\,s per problem).
\end{abstract}

\section{Introduction}


Large language models (LLMs) can solve increasingly complex reasoning problems through model scaling~\citep{DBLP:journals/corr/abs-2001-08361,DBLP:conf/icml/SardanaPDF24} and inference-time scaling~\citep{DBLP:conf/nips/Wei0SBIXCLZ22,DBLP:conf/iclr/0002WSLCNCZ23,DBLP:conf/nips/YaoYZS00N23,DBLP:journals/corr/abs-2510-14901}.
These gains often come with higher computational costs and longer response times, limiting deployment in resource-constrained settings~\citep{DBLP:conf/icml/LeviathanKM23,DBLP:conf/icml/0007ZYLRCLRSZ23}.

Collaborative inference combines models of different capabilities and costs to improve the accuracy--cost trade-off.
Reducing inference cost while preserving accuracy and improving accuracy at a comparable computational cost are two complementary ways to pursue this objective.
While much of the existing literature focuses on the former, an equally important question is how to make more effective use of strong-model computation once it is allocated.
Early routing methods typically make a single query-level decision, assigning the entire problem to either a weak, inexpensive model or a strong, expensive model~\citep{DBLP:journals/corr/abs-2406-18665,DBLP:conf/nips/AggarwalMAPMZGR24, DBLP:journals/corr/abs-2310-03094}. 
Such coarse-grained routing overlooks the non-uniform structure of multi-step reasoning: a few pivotal errors can derail the whole trajectory, while many other steps can be completed reliably by a weaker model~\citep{DBLP:conf/acl/JacoviBBHHT0AG24,DBLP:journals/corr/abs-2601-10245}. 
Recent methods therefore perform collaboration at the reasoning-step level, using process rewards, strong-model evaluation, calibrated confidence, trajectory-level PRM scores, or token-level uncertainty to decide when generation should switch from the weak model to the strong model~\citep{DBLP:conf/icml/LiaoXD0MSSX25,DBLP:journals/corr/abs-2504-07891,DBLP:conf/aaai/LeeKKYJ26,DBLP:journals/corr/abs-2601-10245,DBLP:journals/corr/abs-2601-05110}.

\begin{figure*}[!t]
\centering
\includegraphics[width=\textwidth]{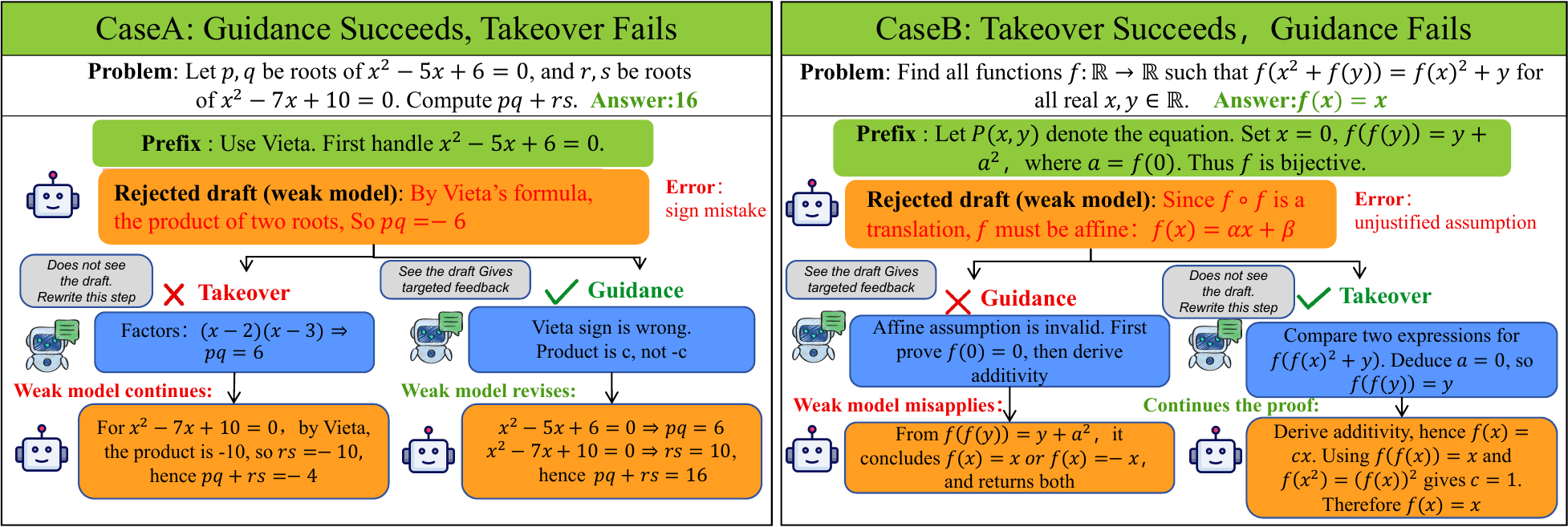}
\caption{Comparison of \textsc{Guidance} and \textsc{Takeover} intervention: (a) \textsc{Guidance} identifies a sign error in the rejected draft and supports a correct revision, while the weak-model continuation after \textsc{Takeover} remains incorrect.
(b) The weak model fails to apply the feedback provided by \textsc{Guidance}, whereas \textsc{Takeover} directly rewrites the step and produces a correct continuation.}
\label{fig:case}
\end{figure*}

Despite this progress, existing step-level methods mainly address \emph{when} the strong model should intervene, while overlooking \emph{how} it should intervene.
\emph{Which forms of strong-model intervention, then, translate into reliable downstream reasoning?}
We introduce \emph{intervention mode} as a new dimension of collaboration and define efficiency as achieving better reasoning outcomes within a given computational budget.

When a weak-model step is judged unreliable, prior methods typically ask the strong model to rewrite the step, an intervention mode we refer to as \textsc{Takeover}. However, \textsc{Takeover} simply replaces the rejected step with a strong-model generation, providing no explicit signal for the weak model to recognize and correct its underlying misconception. Moreover, directly inserting a rewritten step may disrupt the original reasoning trajectory, introducing a context shift when generation returns to the weak model. As illustrated in Figure~\ref{fig:case}, although \textsc{Takeover} corrects the intercepted step, the weak model repeats the same error because the underlying misconception remains unchanged.
To enable richer interaction between the two models, we introduce an alternative intervention mode, \textsc{Guidance}, where the strong model observes the current reasoning context and rejected draft, provides targeted feedback, and lets the weak model revise the step. As shown in Figure~\ref{fig:case}(a), \textsc{Guidance} identifies the underlying error while preserving useful parts of the reasoning trajectory, thereby stabilizing subsequent reasoning. Furthermore, we find that replacing a \textsc{Takeover} intervention with \textsc{Guidance} improves the overall accuracy-cost trade-off in 43.8\% of route points, and turns an incorrect trajectory into a correct one for 28.8\% of problems.

\begin{figure}[t]
\centering
\includegraphics[width=\columnwidth]
{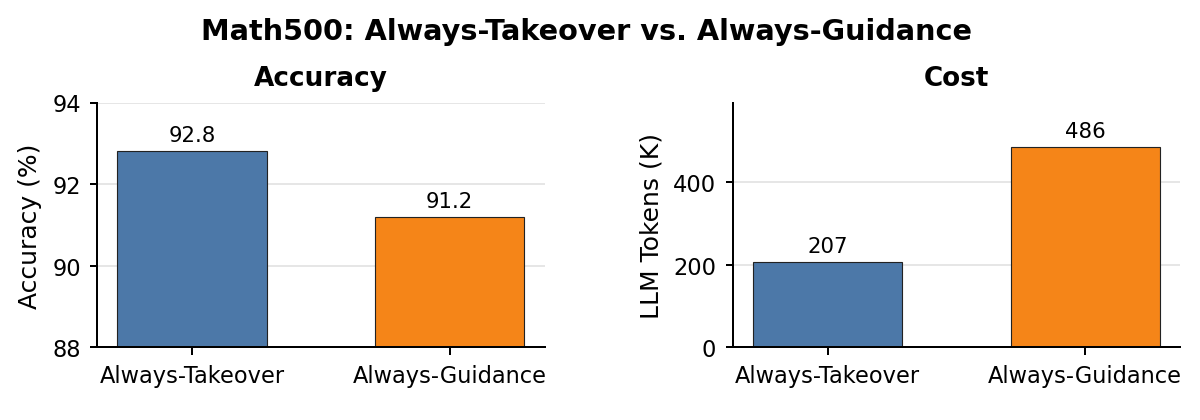}
\caption{Comparison between \textsc{Takeover}-only RSD and
Always-\textsc{Guidance} on MATH500.}
\label{fig:bar1}
\end{figure}

However, \textsc{Guidance} is not uniformly preferable. As shown in Figure~\ref{fig:bar1}, using \textsc{Guidance} as a fixed intervention policy reduces accuracy while increasing strong-model cost. This is because when the existing reasoning is already unrecoverable, or the weak model cannot effectively follow the feedback, revising the draft merely prolongs an unpromising trajectory. Figure~\ref{fig:case}(b) illustrates such a case: although \textsc{Guidance} provides the correct feedback, the weak model remains anchored to its flawed reasoning. In contrast, \textsc{Takeover} directly rewrites the step and provides a more reliable context for subsequent reasoning.

These observations suggest that neither intervention mode consistently dominates the other, motivating adaptive intervention routing. We therefore propose COBIR, a \textbf{CO}unterfactual \textbf{B}ackward-Recurrence \textbf{I}ntervention \textbf{R}outing framework that adaptively selects between \textsc{Guidance} and \textsc{Takeover} at verifier-intercepted route points. Motivated by recent findings that LLM hidden representations encode the reliability of intermediate reasoning states~\citep{DBLP:conf/emnlp/AzariaM23,DBLP:conf/emnlp/SunSS25,DBLP:conf/emnlp/WangX25}, COBIR represents each route point using the hidden representation of the rejected step together with structured trajectory features. It then constructs paired counterfactual continuations under \textsc{Guidance} and \textsc{Takeover}, derives supervision via a backward recurrence under a limited \textsc{Guidance} budget, and trains a lightweight router for online intervention selection.
Across five mathematical reasoning benchmarks, COBIR improves average accuracy over \textsc{Takeover}-only RSD by \textbf{7.00} and \textbf{4.74} percentage points with Qwen2.5-7B-Instruct and Qwen3-4B-Instruct, respectively, at comparable strong-model output-token costs.
With Qwen3-4B-Instruct, COBIR also achieves the lowest mean end-to-end latency (\textbf{10.10}\,s per problem).

\section{Related Work}

\paragraph{Step-Level Collaboration for LLM Reasoning.}

Building on process supervision and step-level verification~\citep{DBLP:conf/iclr/LightmanKBEBLLS24,DBLP:conf/acl/WangLSXDLCWS24}, recent methods allocate strong-model computation within an evolving reasoning trajectory.
RSD uses process rewards to decide whether weak-model steps should be retained or replaced~\citep{DBLP:conf/icml/LiaoXD0MSSX25}, while SpecReason asks the strong model to assess speculative reasoning steps~\citep{DBLP:journals/corr/abs-2504-07891}. STEER routes according to calibrated model confidence~\citep{DBLP:conf/aaai/LeeKKYJ26}, whereas GlimpRouter estimates step difficulty from initial-token entropy~\citep{DBLP:journals/corr/abs-2601-05110}. TRIM models long-horizon accuracy--cost trade-offs using threshold, reinforcement-learning, and POMDP policies~\citep{DBLP:journals/corr/abs-2601-10245}.
Despite differing routing signals and policies, existing step-level methods typically predefine how the strong model intervenes after escalation, whereas COBIR adaptively selects the intervention mode at each intercepted step.

\paragraph{Feedback-Guided Reasoning and Intervention.}

Prior work refines reasoning through iterative feedback from the model itself or a teacher~\citep{DBLP:conf/nips/MadaanTGHGW0DPY23,DBLP:conf/nips/ShinnCGNY23,DBLP:conf/iclr/GouSGSYDC24,DBLP:journals/corr/abs-2503-11336,DBLP:conf/iclr/0006YZXG0Y25}.
Critique-based methods use targeted error analyses for supervision or distillation~\citep{kapusuzoglu2025critique}.
These approaches generally employ feedback as a fixed intervention strategy. In contrast, COBIR treats \textsc{Guidance} and \textsc{Takeover} as complementary intervention modes and adaptively selects between them according to the current reasoning state.

\begin{figure*}[t]
    \centering
    \includegraphics[width=0.95\textwidth]{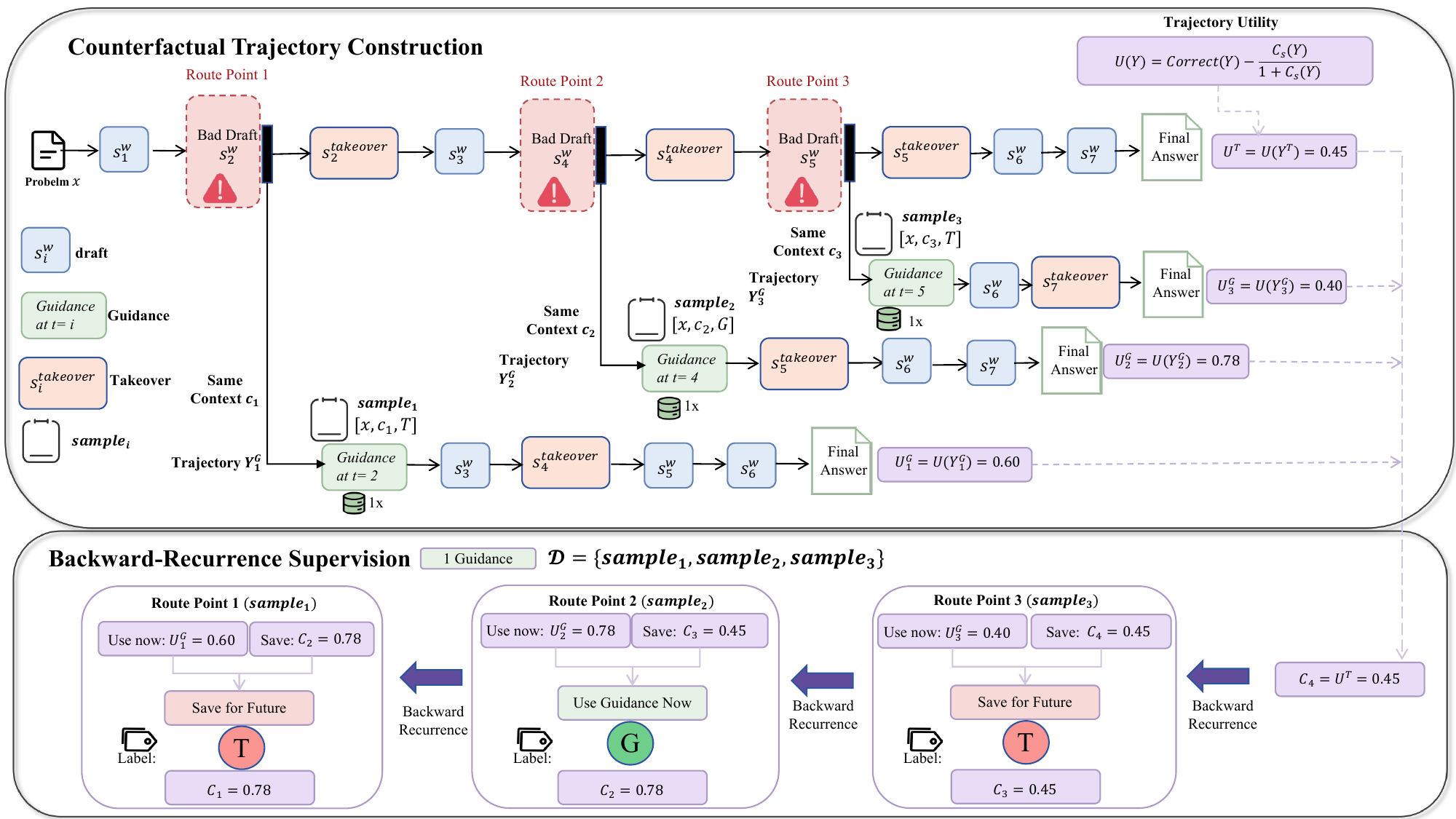}
    \caption{Overview of COBIR's counterfactual supervision construction.
Top: one-\textsc{Guidance}
counterfactual branches are forked from an Always-\textsc{Takeover}
trajectory. Bottom: backward-recurrence derives intervention
labels under a one-\textsc{Guidance} budget.}
    \label{fig:Overview}
\end{figure*}

\section{Method}

\subsection{Intervention in Step-Level Collaboration}
\label{sec:intervention-modes}

\paragraph{Step-Level Collaboration.}
\label{sec:takeover-paradigm}
As discussed above, our goal is to extend step-level collaboration
from intervention timing to intervention-mode selection at
verifier-intercepted steps. We therefore first formalize the
underlying step-level collaboration process.
We consider a multi-step reasoning setting in which an input problem
$x$ is solved by generating a sequence of reasoning steps.
Let
\begin{equation}
h_t=(s_1,\ldots,s_{t-1})
\label{eq:reasoning-context}
\end{equation}
denote the reasoning context before step $t$, where
$s_1,\ldots,s_{t-1}$ are the previously accepted steps.
Conditioned on the problem $x$ and the current context $h_t$, a weak
model $M_w$ first proposes the next reasoning step:
\begin{equation}
s_t^w \sim M_w(\cdot \mid x,h_t).
\label{eq:weak-proposal}
\end{equation}
A step-level verifier $V$ then assigns the proposed step a quality
score:
\begin{equation}
r_t = V(x,h_t,s_t^w),
\label{eq:verifier-score}
\end{equation}
which estimates whether the step is reliable under the current context.
If $r_t \geq \tau_v$, the proposed step is accepted and appended to
the trajectory. Otherwise, it is intercepted and requires a
strong-model intervention. We denote the verifier-intercepted route
points in a completed trajectory $Y$ by:
\begin{equation}
\mathcal{I}(Y)=\{t \mid r_t<\tau_v\}.
\label{eq:route-points}
\end{equation}
Only steps in $\mathcal{I}(Y)$ require an intervention decision; all
other weak-model steps are directly accepted.

\paragraph{Default Intervention: Takeover.}
At a route point $t\in\mathcal{I}(Y)$, prior methods directly ask
the strong model to generate a replacement step from the problem
and accepted reasoning context, an intervention mode we refer to as
\textsc{Takeover}:
\begin{equation}
s_t^s \sim M_s(\cdot \mid x,h_t).
\label{eq:takeover}
\end{equation}
The regenerated step $s_t^s$ is then appended to the trajectory.

Although \textsc{Takeover} can directly replace an unreliable step,
the strong model cannot explicitly diagnose the weak model's error. 
Moreover, directly inserting a strong-model-generated step may
introduce a context shift. As shown in
Figure~\ref{fig:case}(a), the intercepted step is corrected,
but the weak model repeats the same error after resuming generation.

\paragraph{A More Interactive Intervention: Guidance.}
\label{sec:guidance-routing}

In this paper, we introduce
\textsc{Guidance}, where the strong model conditions on the problem, reasoning context, and rejected draft to generate targeted corrective feedback:
\begin{equation}
g_t \sim M_s(\cdot \mid x,h_t,s_t^w).
\label{eq:guidance-message}
\end{equation}
The weak model then revises the current step conditioned on its
original draft and the strong-model \textsc{Guidance}:
\begin{equation}
\tilde{s}_t^w
\sim
M_w(\cdot \mid x,h_t,s_t^w,g_t).
\label{eq:guided-revision}
\end{equation}


Compared with \textsc{Takeover}, \textsc{Guidance} enables the weak model to revise its own reasoning through targeted feedback, thereby preserving useful reasoning and reducing context shift; see Figure~\ref{fig:case}(a). To quantify its potential, we perform a counterfactual analysis on OpenR1-Math by replacing each \textsc{Takeover} intervention with \textsc{Guidance} individually while keeping all other interventions unchanged (Qwen3-4B-Instruct and Gemini-3.1-Flash-Lite are used as weak and strong models, respectively). Such replacement improves the final accuracy--cost trade-off at 43.8\% of route points, and 28.8\% of incorrect Always-\textsc{Takeover} trajectories contain at least one route point where it changes the final prediction from incorrect to correct.

However, \textsc{Guidance} is not uniformly preferable. When the existing reasoning is already unrecoverable, or the weak model cannot effectively follow the feedback, revising the rejected draft merely prolongs an unpromising trajectory; see Figure~\ref{fig:case}(b). Consistent with this observation, Figure~\ref{fig:bar1} shows that \textsc{Always-Guidance} achieves lower accuracy than \textsc{Always-Takeover} while requiring more than twice as many strong-model output tokens.

\paragraph{Adaptive Intervention-Mode Routing.}
Taken together, these observations show that neither intervention
mode consistently dominates the other. Their relative effectiveness
depends on the current reasoning state, motivating adaptive routing
between \textsc{Guidance} and \textsc{Takeover}.
We therefore define
the intervention action at each route point as
\begin{equation}
a_t\in\mathcal{A},
\qquad
\mathcal{A}
=
\{\mathrm{TAKEOVER},\mathrm{GUIDANCE}\}.
\label{eq:intervention-action-space}
\end{equation}

The verifier determines whether intervention is required, whereas the
intervention router determines how to intervene.

Moreover, while Always-\textsc{Guidance} is costly, selectively applying
\textsc{Guidance} at appropriate route points can recover a substantial
number of trajectories that would fail under the
Always-\textsc{Takeover}. We therefore treat \textsc{Guidance} as
a limited intervention resource reserved for the most
critical route point. Thus, in our main setting, each trajectory is constrained to allow at most one \textsc{Guidance} intervention, in order to achieve the best accuracy--cost trade-off; see Appendix~F.

A straightforward approach is to let the weak model decide whether an intercepted step should be handled by \textsc{Guidance} or \textsc{Takeover}. However, the weak model may remain overconfident in its erroneous reasoning, making such self-assessment unreliable (Section~\ref{sec:ablation}). Motivated by prior work showing that hidden representations provide more reliable signals of reasoning reliability~\citep{DBLP:conf/emnlp/AzariaM23,DBLP:conf/emnlp/SunSS25,DBLP:conf/emnlp/WangX25}, we instead formulate intervention-mode selection as a learned prediction problem and train a lightweight router using hidden representations together with structured trajectory features. Figure~\ref{fig:Overview} provides an overview of the framework, while the following subsections describe the route-point representation, counterfactual supervision construction, backward-recurrence learning, and online routing.
The following subsections describe the route-point representation
(Section~\ref{sec:route-point-representation}), paired counterfactual
continuation construction (Section~\ref{sec:counterfactual route-point construction}),
backward-recurrence supervision 
(Section~\ref{sec:backward-recurrence learning}), and router
training and online inference (Section~\ref{sec:budget-constrained online inference}). Algorithm~1 in Appendix~B
summarizes the online routing procedure.


\subsection{Route-Point Representation}
\label{sec:route-point-representation}

To instantiate the learned routing formulation introduced above, we represent each route point
using the hidden representation of the rejected step together with
structured features describing its status in the evolving reasoning
trajectory.

Specifically, we mean-pool the hidden representations over the
rejected weak-step span to obtain $\mathbf{z}_i$. We further construct
a nine-dimensional structured feature vector
$\boldsymbol{\phi}_i$, including the verifier score, step position,
number of previous interceptions, recent bad-step streak statistics,
and length features of the accepted context and rejected step. These
features are selected because they are available before intervention,
require no additional model calls, and characterize the reliability,
progress, failure history, and scale of the current reasoning state.
The complete route-point representation is:
\begin{equation}
o_i=[\mathbf{z}_i;\boldsymbol{\phi}_i],
\label{eq:route-point-representation}
\end{equation}
where $\mathbf{z}_i \in \mathbb{R}^{d_h}$ and
$\boldsymbol{\phi}_i \in \mathbb{R}^{9}$, with $d_h$ denoting
the hidden dimension of the weak model. The hidden representation
captures the semantic information of the rejected step, while the
structured features characterize its trajectory state, providing
complementary signals for intervention-mode routing.

\subsection{Counterfactual Route-Point Construction}
\label{sec:counterfactual route-point construction}

With the route-point representation defined above, the remaining
challenge is to obtain high-quality supervision for learning which
intervention mode should be selected at each verifier-intercepted
route point.
Local supervision signals, such as a PRM-based heuristic or an
LLM judge operating at the current route point, do not directly
observe the downstream correctness and cost induced by each
intervention mode. We therefore construct paired counterfactual
continuations from the same intercepted prefix and evaluate their
completed outcomes using the trajectory utility
\begin{equation}
U(Y)
=
\operatorname{Correct}(Y)
-
\frac{C_s(Y)}{1+C_s(Y)},
\end{equation}
where $\operatorname{Correct}(Y)\in\{0,1\}$ denotes
correctness and $C_s(Y)$ denotes strong-model output-token cost.
The utility prioritizes correctness and breaks correctness ties by
cost.


For each problem, we first generate a default trajectory $Y^T$ by
applying \textsc{Takeover} whenever a verifier-intercepted route
point is encountered, and denote its utility by $U^T=U(Y^T)$.
After the trajectory is completed, suppose it contains $K$ route
points, indexed by $i=1,\ldots,K$. For each route point $i$, we
fork from the same reasoning prefix immediately before its
intervention, replace the \textsc{Takeover} at $i$ with
\textsc{Guidance}, and continue with the default \textsc{Takeover} policy at
subsequent route points. The resulting one-\textsc{Guidance} trajectory is
denoted by $Y_i^G$, with utility $U_i^G=U(Y_i^G)$. The paired outcomes provide a direct estimate of how changing the intervention mode at a specific route point affects the future reasoning path.
Each route point yields a counterfactual record
$d_i=(o_i,U^T,U_i^G)$, and all records form
$\mathcal{D}_{\mathrm{cf}}=\{d_i\}_{i=1}^{N_{\mathrm{cf}}}$.



\begin{figure}[t]
    \centering
    \includegraphics[width=\columnwidth]{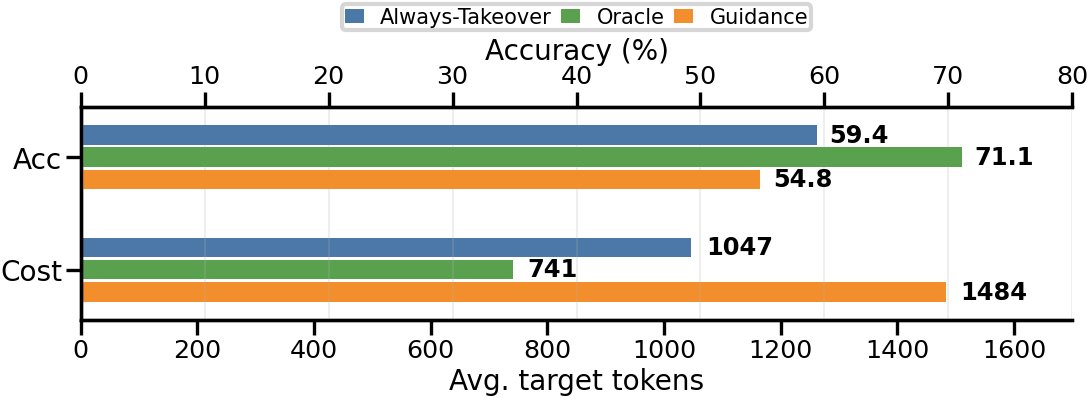}
    \caption{Accuracy--cost comparison of default \textsc{Takeover}, \textsc{Guidance} branches, and oracle selection on OpenR1-Math.}
    \label{fig:counterfactual-oracle}
\end{figure}


Figure~\ref{fig:counterfactual-oracle} compares the default Always-\textsc{Takeover}
trajectory with an oracle trajectory with best utility. Compared with the
default policy, the oracle improves accuracy from 59.4\% to 71.1\%
while reducing average strong-model output tokens from 1,047 to 741,
revealing substantial potential for intervention-mode routing.


\subsection{Backward-Recurrence Supervision}
\label{sec:backward-recurrence learning}

Importantly, we do not directly use the comparison between $U_i^G$ and $U^T$ as the final training label. Under a limited \textsc{Guidance} budget, using \textsc{Guidance} at
route point $i$ is preferred only if it yields higher utility than
reserving the budget for the best future opportunity. The routing decision is therefore a backward-recurrence problem:
whether to spend the only \textsc{Guidance} action now or preserve it for the future.


Let $C_i$ denote the highest trajectory utility obtainable by
applying \textsc{Guidance} at one of route points $i,\ldots,K$, or
by never applying it.
Starting from $C_{K+1}=U^T$, we compute backward:
\begin{equation}
C_i=\max\{U_i^G,C_{i+1}\},
\qquad i=K,\ldots,1.
\end{equation}
then, the corresponding label for the current route point is:
\begin{equation}
y_i =
\begin{cases}
0, & U_i^G>C_{i+1},\\
1, & \text{otherwise},
\end{cases}
\end{equation}
where $y_i=0$ denotes \textsc{Guidance} and $y_i=1$ denotes
\textsc{Takeover}. Thus, \textsc{Guidance} is selected only when
using it at the current route point outperforms every future option.

\begin{table*}[t]
\centering
{\scriptsize
\setlength{\tabcolsep}{0pt}
\renewcommand{\arraystretch}{0.95}
\begin{tabular*}{\textwidth}{
@{\extracolsep{\fill}}
L{0.09\textwidth}
*{15}{C{0.049\textwidth}}
@{\extracolsep{0pt}}
*{3}{G{0.049\textwidth}}
@{}
}
\toprule
\textbf{Method}
& \multicolumn{3}{c}{\textbf{MATH500}}
& \multicolumn{3}{c}{\textbf{AIME24}}
& \multicolumn{3}{c}{\textbf{AIME25}}
& \multicolumn{3}{c}{\textbf{AIME26}}
& \multicolumn{3}{c}{\textbf{HMMT26}}
& \multicolumn{3}{>{\columncolor{gray!12}}c@{}}{\textbf{Avg.}} \\
\cmidrule(lr){2-4}
\cmidrule(lr){5-7}
\cmidrule(lr){8-10}
\cmidrule(lr){11-13}
\cmidrule(lr){14-16}
\cmidrule(lr){17-19}
& Acc $\uparrow$ & Cost $\downarrow$ & $\Delta I$ $\uparrow$
& Acc $\uparrow$ & Cost $\downarrow$ & $\Delta I$ $\uparrow$
& Acc $\uparrow$ & Cost $\downarrow$ & $\Delta I$ $\uparrow$
& Acc $\uparrow$ & Cost $\downarrow$ & $\Delta I$ $\uparrow$
& Acc $\uparrow$ & Cost $\downarrow$ & $\Delta I$ $\uparrow$
& Acc $\uparrow$ & Cost $\downarrow$ & $\Delta I$ $\uparrow$ \\
\midrule

\multicolumn{19}{l}{\textbf{Qwen2.5-7B-Instruct}} \\
\cmidrule{1-19}

LLM-only
& 94.2 & 302.6 & --
& 60.0 & 30.7 & --
& 40.0 & 29.6 & --
& 43.3 & 31.4 & --
& 36.4 & 35.1 & --
& 54.78 & 85.9 & -- \\

SLM-only
& 78.0 & 0.0 & --
& 6.7 & 0.0 & --
& 6.7 & 0.0 & --
& 10.0 & 0.0 & --
& 6.1 & 0.0 & --
& 21.50 & 0.0 & -- \\

\midrule

RSD
& \underline{93.2} & 168.2 & $+.688$
& \underline{56.7} & 37.5 & $-.232$
& \underline{46.7} & 37.1 & $\underline{-.040}$
& \underline{46.7} & 38.1 & $\underline{-.092}$
& 30.3 & 38.5 & $-.272$
& 54.72 & \underline{63.9} & $\underline{+.342}$ \\

STEER
& \textbf{93.6} & 287.0 & $+.015$
& \underline{56.7} & \underline{32.3} & $\underline{-.108}$
& 43.3 & \underline{35.7} & $-.088$
& \textbf{56.7} & \textbf{28.1} & $\mathbf{+.570}$
& \underline{33.3} & \underline{27.0} & $\mathbf{+.167}$
& \underline{56.72} & 82.0 & $+.108$ \\

SpecReason
& 88.8 & \textbf{76.5} & $\mathbf{+1.638}$
& 36.7 & \textbf{24.1} & $-.284$
& 13.3 & \textbf{30.7} & $-.809$
& 20.0 & \underline{31.3} & $-.698$
& 30.3 & \textbf{26.6} & $\underline{+.054}$
& 37.82 & \textbf{37.8} & $+.113$ \\

\midrule

\textbf{COBIR}
& 92.8 & \underline{158.9} & $\underline{+.740}$
& \textbf{66.7} & 38.3 & $\mathbf{-.098}$
& \textbf{50.0} & 39.4 & $\mathbf{-.021}$
& \textbf{56.7} & 48.6 & $-.092$
& \textbf{42.4} & 48.3 & $-.128$
& \textbf{61.72} & 66.7 & $\mathbf{+.557}$ \\

\midrule
\multicolumn{19}{l}{\textbf{Qwen3-4B-Instruct}} \\
\cmidrule{1-19}

LLM-only
& 94.2 & 302.6 & --
& 60.0 & 30.7 & --
& 40.0 & 29.6 & --
& 43.3 & 31.4 & --
& 36.4 & 35.1 & --
& 54.78 & 85.9 & -- \\

SLM-only
& 79.2 & 0.0 & --
& 33.3 & 0.0 & --
& 30.0 & 0.0 & --
& 33.3 & 0.0 & --
& 21.2 & 0.0 & --
& 39.40 & 0.0 & -- \\

\midrule

RSD
& 92.8 & \underline{207.4} & $\underline{+.323}$
& \underline{60.0} & 56.8 & $-.460$
& 36.7 & \textbf{39.3} & $-.495$
& \underline{43.3} & \textbf{36.9} & $-.149$
& \underline{33.3} & 54.7 & $-.488$
& 53.22 & \underline{79.0} & $-.023$ \\

STEER
& \underline{93.6} & 240.4 & $+.208$
& \textbf{63.3} & \underline{43.1} & $\mathbf{-.200}$
& \underline{40.0} & \underline{41.3} & $\underline{-.283}$
& \textbf{46.7} & \underline{43.2} & $\mathbf{-.026}$
& \underline{33.3} & \textbf{42.8} & $\underline{-.347}$
& \underline{55.38} & 82.2 & $\underline{+.086}$ \\

SpecReason
& 80.6 & \textbf{179.3} & $-.842$
& 46.7 & \textbf{42.3} & $-.635$
& \underline{40.0} & 54.4 & $-.456$
& 36.7 & 43.4 & $-.754$
& 21.2 & 50.8 & $-1.00$
& 45.04 & \textbf{74.0} & $-.575$ \\

\midrule

\textbf{COBIR}
& \textbf{94.0} & 213.7 & $\mathbf{+.397}$
& \underline{60.0} & 44.5 & $\underline{-.309}$
& \textbf{46.7} & 47.7 & $\mathbf{+.037}$
& \textbf{46.7} & 44.3 & $\underline{-.048}$
& \textbf{42.4} & \underline{49.6} & $\mathbf{-.013}$
& \textbf{57.96} & 80.0 & $\mathbf{+.296}$ \\

\bottomrule
\end{tabular*}
}
\caption{
Main results across five mathematical reasoning benchmarks under two
weak-model settings.
Cost is measured in thousands of strong-model output tokens, and
$\Delta I$ denotes $\Delta$IBC.
Bold and underlined values indicate the best and second-best collaborative
results within each weak-model setting, respectively.
Rankings are determined using unrounded values.
}
\label{tab:main-results}
\end{table*}

\subsection{Router Training and Online Inference}
\label{sec:budget-constrained online inference}


Using these labels, we train a lightweight router $f_\theta$ to
predict the probability of \textsc{Takeover}:
\begin{equation}
p_i = f_\theta(\mathbf{o}_i)
    = P_\theta(y_i=1 \mid \mathbf{o}_i).
\end{equation}
We optimize the router using the binary cross-entropy loss:
\begin{equation}
\mathcal{L}_{\mathrm{BCE}}(\theta)
=
-\frac{1}{N_{\mathrm{cf}}}
\sum_{i=1}^{N_{\mathrm{cf}}}
\left[
y_i \log p_i
+
(1-y_i)\log(1-p_i)
\right].
\end{equation}
At deployment time, a route point is assigned to \textsc{Guidance}
when $p_i<\tau_r$ and to \textsc{Takeover} otherwise.
The routing threshold $\tau_r$ is calibrated on validation
trajectories to optimize the final accuracy--cost trade-off.

Algorithm~1 in Appendix~B summarizes online inference. At each
step, the weak-model proposal is accepted if it passes the verifier;
otherwise, the intervention router selects between
\textsc{Guidance} and \textsc{Takeover}, subject to the remaining
\textsc{Guidance} budget. The resulting routing rule is

\begin{equation}
\bar{a}_t =
\left\{
\begin{array}{ll}
\mathrm{ACCEPT}, & \mbox{if } r_t \geq \tau_v,\\
\mathrm{GUIDANCE}, & \mbox{if } r_t < \tau_v,\ p_i < \tau_r,\ b=1,\\
\mathrm{TAKEOVER}, & \mbox{otherwise,}
\end{array}
\right.
\end{equation}
where $b\in\{0,1\}$ indicates whether the \textsc{Guidance} budget remains
available at step $t$.

\section{Experiments}

\subsection{Experimental Setup}
\label{sec:experimental-setup}

\paragraph{Benchmarks.}
We evaluate COBIR on five mathematical reasoning benchmarks: MATH500~\citep{DBLP:conf/nips/HendrycksBKABTS21}, AIME24~\citep{aime24}, AIME25~\citep{aime25}, AIME26~\citep{aime26}, and HMMT26~\citep{DBLP:journals/corr/abs-2605-00674}. All evaluation benchmarks are excluded from router training and threshold calibration. For each weak-model setting, we train a
model-specific router and calibrate its threshold only on the
corresponding OpenR1-Math validation split. The resulting router and
threshold are then fixed across all five benchmarks, without
benchmark-specific fine-tuning or recalibration.

\paragraph{Model Configuration.}
We evaluate COBIR with two weak-model backbones $M_w$:
Qwen2.5-7B-Instruct~\citep{DBLP:journals/corr/abs-2412-15115}
and Qwen3-4B-Instruct~\citep{qwen3technicalreport}.
Across both settings, we use Gemini-3.1-Flash-Lite~
\citep{googledeepmind2026gemini31flashlite} as the default strong
model $M_s$ and Skywork-o1-Open-PRM-Qwen2.5-7B~
\citep{he_2024_16998085} as the verifier $V$.
To evaluate robustness to the strong model, we additionally replace
Gemini-3.1-Flash-Lite with DeepSeek-V4-Flash~
\citep{DBLP:journals/corr/abs-2606-19348} in
Section~\ref{sec:teacher-robustness}.
Following RSD~\citep{DBLP:conf/icml/LiaoXD0MSSX25}, we set
$\tau_v=0.7$. The main experiments allow at most one
\textsc{Guidance} intervention per problem. Complete implementation details are provided in
Appendix~D,
while the \textsc{Guidance} prompts and inference-time budget analysis are
provided in Appendices~C
and~F.

\paragraph{Baselines.}
We compare COBIR with two standalone inference settings and three representative step-level collaboration methods: \textbf{RSD}~\citep{DBLP:conf/icml/LiaoXD0MSSX25},
\textbf{STEER}~\citep{DBLP:conf/aaai/LeeKKYJ26}, and
\textbf{SpecReason}~\citep{DBLP:journals/corr/abs-2504-07891}.
For the query-level comparison in Figure~\ref{fig:query-level-routing},
we additionally evaluate five variants of two representative
query-level routing methods, RouteLLM and AutoMix
~\citep{DBLP:journals/corr/abs-2406-18665,DBLP:conf/nips/AggarwalMAPMZGR24}.
All collaborative baselines use the same model pair and decoding
configuration as COBIR. In particular, COBIR and RSD share the same
verifier and route-point detection rule, isolating the effect of
adaptive intervention-mode selection.

\paragraph{Training Data and Router.}
For each weak model, we independently construct counterfactual
training data using the same $2{,}000$ problems sampled from
OpenR1-Math~\citep{openr1}.
After filtering, the
Qwen2.5-7B and Qwen3-4B datasets contain
$5{,}823$ and $9{,}239$ route-point records,
respectively. Each dataset is split into training and validation
sets at the problem level using an 80/20 ratio. 
We train one
lightweight router for each weak model and calibrate its routing
threshold exclusively on the corresponding validation set.
architecture and training details are deferred to
Appendix~D.

\paragraph{Evaluation Metrics.}
We report final-answer \textbf{accuracy},
\textbf{strong-model output-token cost}, and $\Delta$IBC.
Following prior work~\citep{DBLP:journals/corr/abs-2601-10245},
we count output tokens across all strong-model calls,
excluding input tokens and weak-model generation.
In Table~\ref{tab:main-results}, we compute Avg.\ $\Delta$IBC from mean accuracy
and mean output-token totals across benchmarks. Higher $\Delta$IBC indicates a better accuracy--cost trade-off.
Table~\ref{tab:efficiency} averages per-problem measurements within
each benchmark, then weights all five benchmarks equally.

\subsection{Main Results}

\begin{figure}[t]
\centering
\includegraphics[width=\columnwidth]{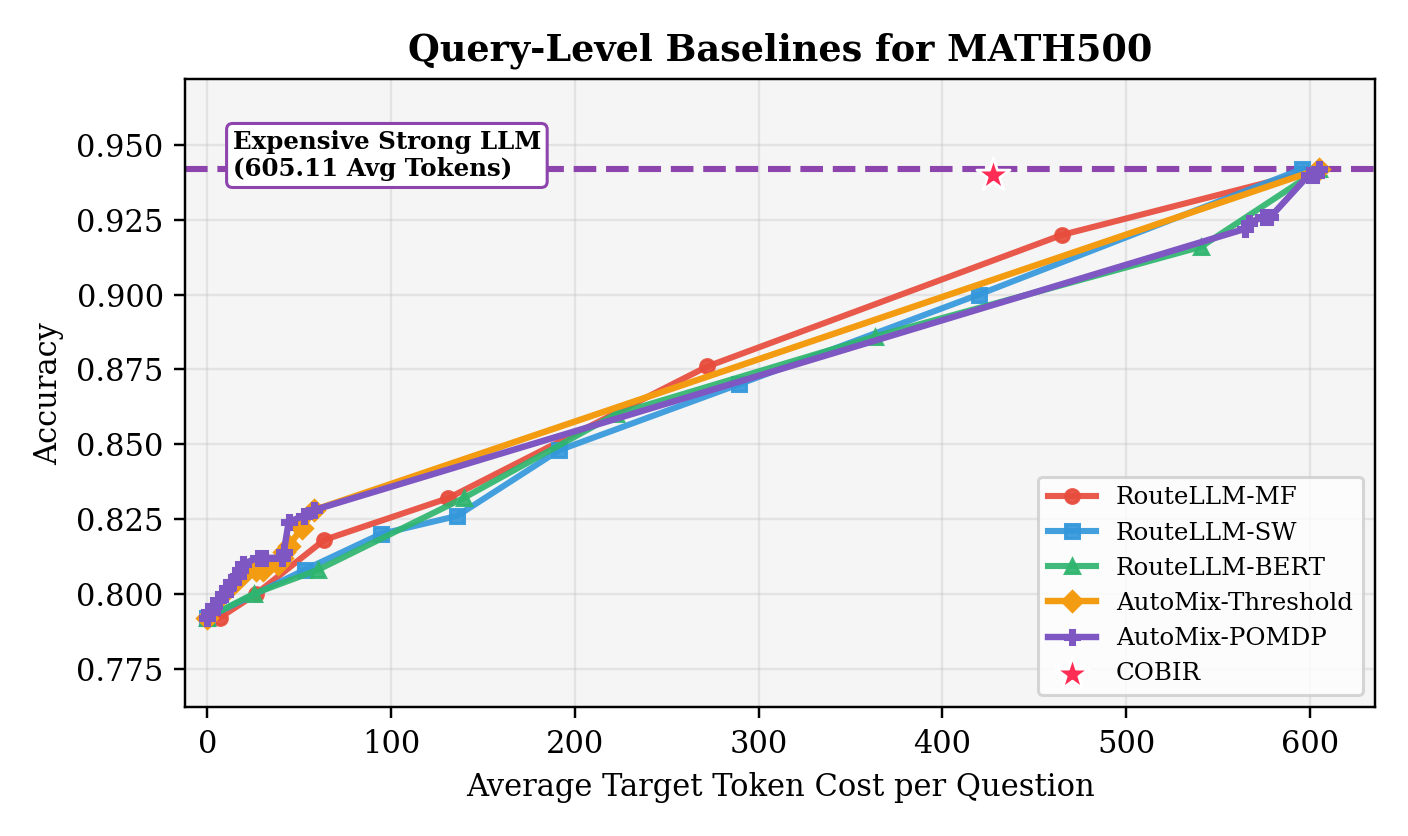}
\caption{Accuracy--cost trade-off against query-level routing
baselines on MATH500 using Qwen3-4B-Instruct as the weak model.
Cost denotes average strong-model output tokens per problem.}
\label{fig:query-level-routing}
\end{figure}

\begin{table}[t]
\centering
\begin{tabular*}{\columnwidth}{@{\extracolsep{\fill}}lrrr@{}}
\toprule
\textbf{Method} & \textbf{In} $\downarrow$ & \textbf{Out} $\downarrow$ & \textbf{Time (s)} $\downarrow$ \\
\midrule
RSD & \textbf{5,290} & 1,301 & \underline{10.44} \\
STEER & 6,052 & \textbf{1,206} & 11.56 \\
SpecReason & 46,407 & 1,314 & 43.76 \\
\textbf{COBIR} & \underline{5,533} & \underline{1,296} & \textbf{10.10} \\
\bottomrule
\end{tabular*}
\caption{Strong-model input (In) and output (Out) tokens
and end-to-end time per problem with Qwen3-4B-Instruct.}
\label{tab:efficiency}
\end{table}

\paragraph{Overall Performance.}
COBIR leads in average accuracy
and $\Delta$IBC for both weak models (Table~\ref{tab:main-results}).
With Qwen2.5-7B-Instruct and Qwen3-4B-Instruct, COBIR
reaches \textbf{61.72\%} and \textbf{57.96\%} accuracy, ahead of
STEER by \textbf{5.00} and \textbf{2.58} percentage points,
respectively. Mean output tokens per benchmark fall from
$82.0$K to $66.7$K and from $82.2$K to $80.0$K.
COBIR exceeds the best competing average $\Delta$IBC by
\textbf{0.215} and \textbf{0.210} and surpasses LLM-only inference
by \textbf{6.94} and \textbf{3.18} accuracy points, respectively,
while using fewer strong-model output tokens.
Gains across benchmarks of varying difficulty suggest that the policy generalizes beyond the router's training data.
Compared with \textsc{Takeover}-only RSD, COBIR gains 7.00 and
4.74 points at similar costs ($66.7$K vs.\ $63.9$K and
$80.0$K vs.\ $79.0$K).
Both backbones benefit from adaptive intervention-mode selection.




\paragraph{End-to-End Efficiency.}
COBIR has the lowest mean latency at 10.10\,s (Table~\ref{tab:efficiency}).
It uses 519 fewer input tokens and 90 more output tokens
per problem than STEER.

\paragraph{Comparison with Query-Level Routing.}
Figure~\ref{fig:query-level-routing} compares COBIR with query-level routing baseline, RouteLLM~\citep{DBLP:journals/corr/abs-2406-18665} and AutoMix~\citep{DBLP:conf/nips/AggarwalMAPMZGR24} on MATH500 using Qwen3-4B-Instruct as the weak model. COBIR achieves \textbf{94.0\%} accuracy with $427.4$ average strong-model tokens, approaching LLM-only accuracy ($94.2\%$) while reducing strong-model output tokens by \textbf{29.4\%}. In comparison, representative query-level variants achieve only \textbf{91.6--92.2\%} accuracy with $465.1$--$564.6$ tokens. This gap supports the benefit of fine-grained step-level intervention over routing whole query.



\begin{table}[!t]
\centering
{\scriptsize
\setlength{\tabcolsep}{1.5pt}
\renewcommand{\arraystretch}{1.08}
\begin{tabular*}{\columnwidth}{@{\extracolsep{\fill}}lccc>{\columncolor{gray!12}}c@{}}
\toprule
\textbf{Method}
& \textbf{AIME24}
& \textbf{AIME25}
& \textbf{AIME26}
& \textbf{Avg.} \\
& \textit{Acc./Cost}
& \textit{Acc./Cost}
& \textit{Acc./Cost}
& \textit{Acc./Cost} \\
\midrule

\multicolumn{4}{@{}l}{\textbf{(a) Intervention mode}} & \\
Guidance
& \(50.0\,/\,142.5\)
& \(36.7\,/\,175.9\)
& \(30.0\,/\,133.8\)
& \(38.9\,/\,150.7\) \\
Takeover (RSD)
& \(\mathbf{60.0}\,/\,56.8\)
& \(36.7\,/\,\mathbf{39.3}\)
& \(43.3\,/\,\mathbf{36.9}\)
& \(46.7\,/\,\mathbf{44.3}\) \\
Random
& \(53.3\,/\,66.2\)
& \(43.3\,/\,91.9\)
& \(43.3\,/\,76.2\)
& \(46.6\,/\,78.1\) \\
Self Judge
& \(53.3\,/\,97.7\)
& \(36.7\,/\,102.9\)
& \(33.3\,/\,103.0\)
& \(41.1\,/\,101.2\) \\
\textbf{COBIR}
& \(\mathbf{60.0}\,/\,\mathbf{44.5}\)
& \(\mathbf{46.7}\,/\,47.7\)
& \(\mathbf{46.7}\,/\,44.3\)
& \(\mathbf{51.1}\,/\,45.5\) \\

\midrule
\multicolumn{4}{@{}l}{\textbf{(b) Backward-recurrence supervision}} & \\
w/o BR
& \(56.7\,/\,49.7\)
& \(36.7\,/\,100.6\)
& \(43.3\,/\,58.4\)
& \(45.6\,/\,69.6\) \\
\textbf{COBIR}
& \(\mathbf{60.0}\,/\,\mathbf{44.5}\)
& \(\mathbf{46.7}\,/\,\mathbf{47.7}\)
& \(\mathbf{46.7}\,/\,\mathbf{44.3}\)
& \(\mathbf{51.1}\,/\,\mathbf{45.5}\) \\

\midrule
\multicolumn{4}{@{}l}{\textbf{(c) Router input features}} & \\
Structured
& \(\mathbf{66.7}\,/\,51.4\)
& \(43.3\,/\,\mathbf{41.1}\)
& \(40.0\,/\,\mathbf{39.9}\)
& \(50.0\,/\,\mathbf{44.1}\) \\
Hidden
& \(56.7\,/\,52.9\)
& \(36.7\,/\,45.8\)
& \(40.0\,/\,47.1\)
& \(44.5\,/\,48.6\) \\
\textbf{COBIR}
& \(60.0\,/\,\mathbf{44.5}\)
& \(\mathbf{46.7}\,/\,47.7\)
& \(\mathbf{46.7}\,/\,44.3\)
& \(\mathbf{51.1}\,/\,45.5\) \\
\bottomrule
\end{tabular*}
}
\caption{Ablations on AIME24--26 using Qwen3-4B-Instruct as the
weak model. Entries report accuracy (\%)/strong-model output cost
(K), with macro-averages in Avg. Best results within each panel are
bolded.}
\label{tab:ablation-studies}
\end{table}

\subsection{Ablation Studies}
\label{sec:ablation}


The ablations use Qwen3-4B-Instruct as
the weak model and Gemini-3.1-Flash-Lite as the strong model.
Table~\ref{tab:ablation-studies} evaluates the contributions of adaptive
intervention-mode routing, backward-recurrence supervision, and router
input features on AIME24--26.

\paragraph{Intervention-Mode Routing.}
Panel (a) examines whether the intervention mode can be determined by a fixed or random policy. COBIR achieves the highest average accuracy of 51.1\% at a cost
comparable to \textsc{Takeover}-only RSD (45.5K vs.\ 44.3K tokens),
improving accuracy by \textbf{4.4} percentage points. Random Routing obtains accuracy comparable to RSD but consumes substantially more strong-model tokens. Always-\textsc{Guidance} performs considerably worse in both accuracy and cost, showing that \textsc{Guidance} should not be applied indiscriminately. Using the weak model to judge the routing itself also leads to unsatisfactory results. These results demonstrate that neither intervention mode is uniformly preferable; the benefit arises from adapting the intervention to the current reasoning state.

\paragraph{Effect of Backward-Recurrence.}
Panel (b) evaluates the backward-recurrence target construction. Removing this component, which directly constructs labels comparing each $U_i^G$ with $U^T$, decreases average accuracy from \textbf{51.1\%} to \textbf{45.6\%} and increases cost from \textbf{45.5K} to \textbf{69.6K} tokens. This result supports the central motivation of COBIR: under a limited \textsc{Guidance} budget, an intervention that is locally beneficial should not necessarily be applied immediately, because reserving \textsc{Guidance} for a later route point can yield greater trajectory-level utility.

\paragraph{Effect of Router Features.}
Panel (c) studies the information used by the intervention router. Structured trajectory features alone provide a strong baseline, reaching \textbf{50.0\%} average accuracy with the lowest average cost. By contrast, the hidden representation alone reaches \textbf{44.5\%}, indicating that intercepted-step semantics are insufficient as the sole routing signal. Combining the hidden representation with structured features achieves the highest average accuracy of \textbf{51.1\%}, with improvements on both AIME25 and AIME26. These results suggest that structured trajectory state provides the primary decision signal, while the hidden representation contributes complementary information about the intercepted weak-model step.


\subsection{Robustness to the Strong Model}
\label{sec:teacher-robustness}

\begin{figure}[t]
    \centering
    \includegraphics[width=\linewidth]{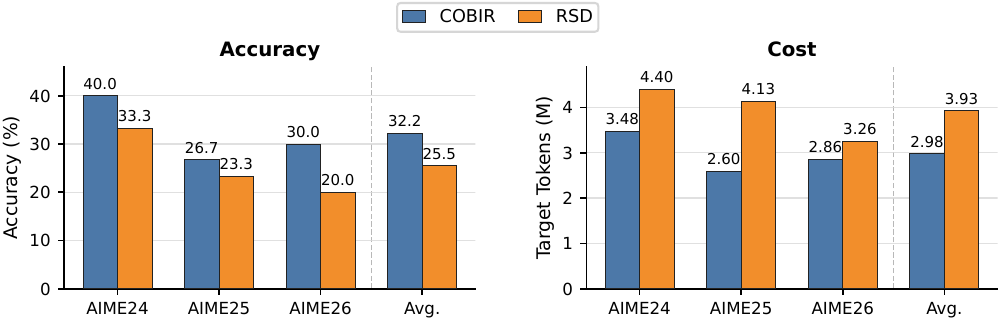}
    \caption{Comparison with RSD using DeepSeek-V4-Flash as
    the strong model.}
    \label{fig:teacher-robustness}
\end{figure}

We further replace Gemini-3.1-Flash-Lite with DeepSeek-V4-Flash
while retaining Qwen3-4B-Instruct as the weak model to evaluate COBIR's robustness to strong model, without retraining or threshold recalibration.
As shown in Figure~\ref{fig:teacher-robustness}, COBIR
consistently outperforms RSD across all three benchmarks,
improving average accuracy from $25.5\%$ to $32.2\%$
(\textbf{+6.7 points}). Meanwhile, it reduces strong-model cost
from $3.93$M to $2.98$M tokens (\textbf{-24.2\%}).
These results
show that adaptive intervention-mode routing remains robust
under a different strong model and, more importantly, that a router
trained with one model pair can transfer effectively to another
without adaptation.

Please refer to the Appendix for additional analyses, including
counterfactual-supervision ablations (Appendix~A), comparisons
with SLM-judge routing (Appendix~E), and inference-time
Guidance-budget sensitivity (Appendix~F).

\section{Conclusion}

We presented COBIR, a step-level routing framework that extends collaborative reasoning from deciding \emph{when} to invoke a strong model to \emph{how} it should intervene. Trained on paired counterfactual continuations and backward-recurrence targets, COBIR adaptively selects between \textsc{Guidance} and \textsc{Takeover} under a limited \textsc{Guidance} budget. Across five mathematical reasoning benchmarks, COBIR achieves the best average accuracy and $\Delta$IBC among collaborative baselines. These results highlight the value of adaptive intervention selection for efficient collaborative reasoning.

\FloatBarrier

\section*{Acknowledgments}
\begin{samepage}
This paper was supported by Ningbo Key Research and Development Program (No. 2025Z190). Haobo Wang is supported by the Ningbo Yongjiang Talent Introduction Programme (No. 2023A-399-G).

\end{samepage}

\bibliography{aaai2027}

\end{document}